\documentclass[conference]{IEEEtran}
\usepackage{times}
\usepackage[numbers]{natbib}
\usepackage{multicol}
\usepackage{amsmath,amssymb}
\usepackage{graphicx}
\usepackage{booktabs}
\usepackage{algorithm}
\usepackage{algpseudocode}
\usepackage{xcolor}
\usepackage[bookmarks=true,hidelinks]{hyperref}
\newcommand{\papertitle}{Collective Robot Learning\\through Shared Motor Experience}
\newcommand{\Loss}{\mathcal{L}}
\newcommand{\Dataset}{\mathcal{D}}
\graphicspath{{figures/}}
\newcommand{\new}[1]{#1}

\hypersetup{pdftitle={Collective Robot Learning through Shared Motor Experience},pdfauthor={Zhekai Duan, Kevin Ziyang Xie, Xiangyu Wen, Shikai Geng, Ziyue Xu, Ramana Rao Kompella, Gaowen Liu, Chris Xiaoxuan Lu},pdfsubject={},pdfkeywords={}}

\begin{document}
\title{\papertitle}
\author{\IEEEauthorblockN{Zhekai Duan\textsuperscript{1}, Kevin Ziyang Xie\textsuperscript{1}, Xiangyu Wen\textsuperscript{1}, Shikai Geng\textsuperscript{1},\\
Ziyue Xu\textsuperscript{2}, Ramana Rao Kompella\textsuperscript{3}, Gaowen Liu\textsuperscript{3}, Chris Xiaoxuan Lu\textsuperscript{1}}
\IEEEauthorblockA{\textsuperscript{1}University College London \quad \textsuperscript{2}NVIDIA \quad \textsuperscript{3}Cisco Research}}
\maketitle

\begin{abstract}
Deploying generalist vision-language-action (VLA) policies across diverse
environments continually generates valuable robot data, from policy rollouts to
newly collected demonstrations, yet this experience is largely wasted because
multi-view camera videos capture private spaces or are costly to transmit and
store centrally. Federated learning (FL) avoids centralizing raw data, but
parameter averaging degrades when heterogeneous clients specialize to distinct
scenes and tasks. This raises a central question: how can we enable effective
federated learning across heterogeneous robot clients without sharing camera
images? In a controlled modality-ablation probe, while visual observations
remain essential for scene perception and object interaction, language and
proprioceptive state alone capture coarse closed-loop trajectory structure.
Building on this finding, we hypothesize that sharing image-free motor
experience consisting of encoded instructions, states, and actions can
supervise absent tasks and mitigate cross-client interference during
aggregation. We test this hypothesis through federated co-training, where each
client trains jointly on local demonstrations and shared peer data, updating
only the action module on peer experience and weighting senders by trajectory
consistency to preserve visual grounding. Evaluations with $\pi_{0.5}$ and
GR00T N1.7 across LIBERO, RoboCasa365, and real-world experiments support our
hypothesis, consistently outperforming FedAvg and common FL drift-mitigation
algorithms.

\end{abstract}
\IEEEpeerreviewmaketitle

\section{Introduction}
\label{sec:introduction}

Vision-language-action (VLA)
models~\citep{black2024pi0,physicalintelligence2025pi05,nvidia2026groot17} have
substantially advanced generalist manipulation, yet improving them across
diverse tasks and environments still relies on robot interaction data that
remains far scarcer than web-scale vision--language
data~\citep{khazatsky2024droid}. As generalist policies are deployed across
distributed labs, homes, and workspaces, each site continually generates
valuable data, including policy rollouts and newly collected demonstrations. In practice, this deployment experience is largely wasted rather than fed back
into the pretrained policy, as multi-view camera videos capture private spaces
or are costly to transmit and store centrally.

\suppressfloats[t]%
\begin{figure}[t]
  \centering
  \includegraphics[width=\columnwidth]{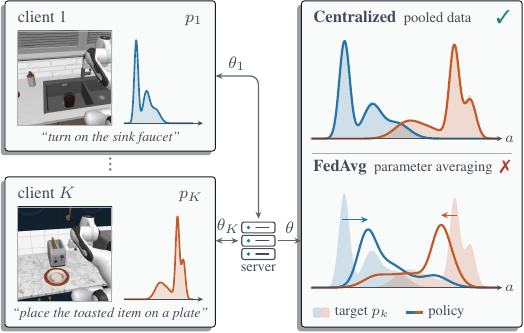}
  \caption{\textbf{Federated learning across heterogeneous robot clients.}
  When clients train on distinct tasks, parameter averaging can deviate from
  each task's demonstrated actions (schematic densities; scenes from
  RoboCasa365~\citep{nasiriany2026robocasa365}).}
  \label{fig:conditional-flow-setting}
\end{figure}

Federated learning (FL)~\citep{mcmahan2017fedavg,duan2026federated} provides a
potential solution by aggregating policy updates without centralizing raw data.
However, robot deployments are highly heterogeneous across clients, differing in
visual scenes, instructions, and action
trajectories~\citep{miao2025fedvla,zhou2026forgevla,liu2026fedmvla}. When each
client fits a policy solely to its local demonstrations
(Fig.~\ref{fig:conditional-flow-setting}), client updates specialize locally and
conflict under parameter averaging (FedAvg)~\citep{mcmahan2017fedavg}. This
raises our research question: \emph{How can we enable effective federated learning
across highly heterogeneous robot clients?}

We hypothesize that \emph{sharing lightweight motor experience without bulky and
sensitive images can provide supervision on absent tasks and mitigate
cross-client interference during aggregation.} While vision remains essential for
scene-level perception and object interaction, a controlled modality-ablation
probe (Sec.~\ref{sec:insights}) indicates that
proprioceptive state anchors rollouts onto valid trajectories and language
disambiguates task modes, enabling their combination to capture coarse
task-level trajectory structure without images.

Building on this insight, we propose federated co-training with \emph{shared
motor experience} (Sec.~\ref{sec:method}), comprising three design choices:
(i)~exchanging lightweight motor records of frozen instruction embeddings,
states, and action chunks while keeping camera images local; (ii)~training the
full policy locally while updating only the action module on peer motor records
to preserve visual grounding; and (iii)~weighting each sender by its
path-signature trajectory consistency to regulate shared supervision under a
lack of visual guidance.

Evaluations with $\pi_{0.5}$~\citep{physicalintelligence2025pi05} and GR00T
N1.7~\citep{nvidia2026groot17} on LIBERO~\citep{liu2023libero},
RoboCasa365~\citep{nasiriany2026robocasa365}, and \new{real-world and }real-to-sim SO-101
manipulation~\citep{yang2026robolab} support our hypothesis: federated
co-training outperforms FedAvg and standard FL drift-mitigation baselines,
approaching centralized training with images kept local, while ablations and
spatial perturbations confirm the roles of action-only shared updates, sender
weighting, and local visual refinement.

\begin{figure*}[t]
  \centering
  \includegraphics[width=.95\textwidth]{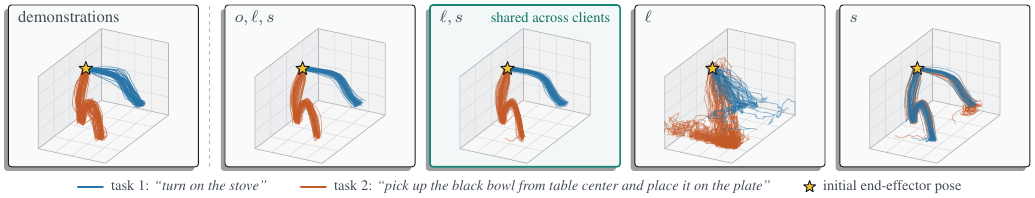}
  \caption{\textbf{End-effector rollout trajectories under different conditioning modalities.}
  Demonstrations (left) and closed-loop $\pi_{0.5}$ rollouts (50 per task) for
  turning on the stove (blue) and placing the black bowl on the plate (orange)
  across two LIBERO scenes sharing an initial arm pose. Without images $o$,
  language $\ell$ alone drifts off demonstrated paths and state $s$ alone splits
  across tasks, whereas highlighted $(\ell, s)$ matches both task trajectories
  (Table~\ref{tab:probe-sigmmd}).}
  \label{fig:condition-probe}
\end{figure*}

\section{Related Work}
\label{sec:related-work}

Recent work explores federated learning for VLA models primarily through
specialized architectures or aggregation rules. FedVLA~\citep{miao2025fedvla}
and FedMVLA~\citep{liu2026fedmvla} use custom model architectures, such as
mixture-of-experts scene routing or modality-decoupled compression, paired with
specialized server aggregation rather than post-training off-the-shelf
generalist VLA checkpoints.
ForgeVLA~\citep{zhou2026forgevla} adapts a pretrained VLA, but targets missing
language annotations via auxiliary instruction classifiers, contrastive losses,
and adaptive aggregation. Most closely related, a recent empirical
study~\citep{duan2026federated} benchmarks federated fine-tuning directly on
off-the-shelf pretrained VLAs, showing that standard FedAvg outperforms
alternative FL optimizers yet still degrades under strong task and scene
heterogeneity when clients exchange model updates alone.

Rather than modifying pretrained VLA architectures, replacing FedAvg, or sharing
complete demonstrations~\citep{zhao2018noniid}, we mitigate cross-client
heterogeneity by sharing lightweight, image-free motor experience across
clients.

\section{Preliminaries}
\label{sec:preliminaries}

\textbf{Conditional flow-matching policies.}
We consider robot demonstrations $(o, \ell, s, a)$ with camera images $o$,
language instruction $\ell$, proprioceptive state $s$, and action chunk $a$ over
horizon $H$. Flow-matching policies~\citep{lipman2022flow,black2024pi0} model
$p_\theta(a \mid o, \ell, s)$ via a velocity field $v_\theta(a_\tau, \tau \mid
o, \ell, s)$ with parameters $\theta$, coupling a multimodal backbone for $(o,
\ell)$ with an action module predicting $v_\theta$~\citep{physicalintelligence2025pi05,nvidia2026groot17}.
Given $a_0 \sim \mathcal{N}(0, I)$ and $\tau \in [0, 1]$ with $a_\tau =
(1-\tau)a_0 + \tau a$, training minimizes
\begin{equation}
  \Loss(\theta; a \mid o, \ell, s)
  = \mathbb{E}_{\tau,a_0}[\|v_\theta(a_\tau, \tau \mid o, \ell, s) - (a - a_0)\|_2^2],
  \label{eq:cfm}
\end{equation}
and inference integrates $v_\theta(a_\tau, \tau \mid o, \ell, s)$ from $\tau=0$
to $1$.

\textbf{Federated robot learning.}
We focus on $K$ clients that share a robot embodiment and state--action space
across distinct visual scenes and tasks. Starting from a pretrained policy $\theta$, each client holds a
local dataset $\Dataset_k$ of complete demonstrations $(o, \ell, s, a)$. Without centralizing $\{\Dataset_k\}_{k=1}^K$, each round
initializes $\theta_k \gets \theta$, optimizes Eq.~\ref{eq:cfm} on $\Dataset_k$,
and averages client policies via FedAvg~\citep{mcmahan2017fedavg},
$\theta \gets \frac{1}{K}\sum_{k=1}^{K}\theta_k$. Under client heterogeneity, fitting $\theta_k$
solely to $\Dataset_k$ specializes $v_{\theta_k}$ locally while drifting on
absent tasks, degrading $v_\theta$.

\begin{figure*}[t]
  \centering
  \includegraphics[width=.91\textwidth]{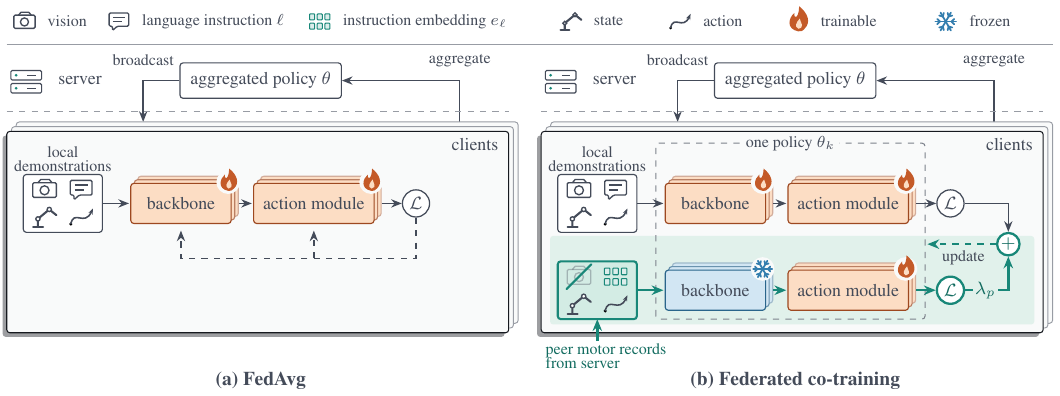}
  \caption{\textbf{Federated co-training with shared motor experience.} FedAvg trains each
  client only on local demonstrations. Our method adds shared image-free motor records
  $(e_\ell, s, a)$ weighted by $\lambda_p$, updating only the action module on
  the shared loss while preserving visually grounded local training.}
  \label{fig:federated-cotraining}
\end{figure*}

\section{Conditioning Modalities in Action Generation}
\label{sec:insights}

Ideally, a federated policy should capture an action distribution comparable to
centralized training on $\bigcup_{k=1}^{K}\Dataset_k$. Sharing actions provides
clients with absent tasks, yet actions alone lack context for which task to
execute and when each motion applies. Complete demonstrations supply this
context, but camera images $o$ are sensitive and bulky to transmit. While visual
perception remains essential at deployment, we probe how much task-level
trajectory structure non-visual modalities retain in closed-loop rollouts.

\textbf{Controlled modality-ablation probe.}
We study two manipulation tasks in LIBERO~\citep{liu2023libero} across distinct
tabletop scenes that share nearly identical initial end-effector poses ($0.3\,$cm
apart) and reach distinct targets ($48\,$cm apart): \emph{``turn on the stove''}
and \emph{``pick up the black bowl from table center and place it on the
plate''}. Following the $\pi_{0.5}$ fine-tuning
recipe~\citep{physicalintelligence2025pi05}, we train eight centralized policies
across all subsets of $(o, \ell, s)$ for $3{,}000$ steps (batch size $256$,
AdamW at $5\times 10^{-5}$). To omit a modality, we mask out camera tokens for
$o$, supply an empty string for $\ell$, or replace $s$ with its dataset mean. We
run $50$ closed-loop rollouts per task, replanning every $5$ steps
(Fig.~\ref{fig:condition-probe}).

To quantify how closely closed-loop rollouts match the demonstrated trajectory
distribution, we use signature maximum mean discrepancy
(SigMMD)~\citep{chevyrev2022signature}, which compares sequential paths of
variable length. For a trajectory
$X=(x_0,\ldots,x_T)$, its level-five discrete path signature with linear kernel
$\kappa(x,y)=\langle x,y\rangle$ and tensor normalization $\Lambda$ is
\[
  \Phi(X)=\Lambda\!\left(\prod_{t=1}^{T}
  \bigl(1+\kappa(x_t,\cdot)-\kappa(x_{t-1},\cdot)\bigr)\right),
\]
and SigMMD measures mean-signature distance,
\begin{equation}
  D_{\mathrm{sig}} =
  \bigl\| \mathbb{E}_{\mathrm{rollout}}[\Phi(X)]
        - \mathbb{E}_{\mathrm{demo}}[\Phi(X)] \bigr\|_2 .
  \label{eq:probe-sigmmd}
\end{equation}
We report the U-statistic estimate $\widehat D_{\mathrm{sig}}$ on standardized
end-effector paths and action sequences (cumulative pose commands plus gripper)
in Table~\ref{tab:probe-sigmmd}.

\begin{table}[t]
  \centering
  \caption{Estimated SigMMD $\widehat D_{\mathrm{sig}}$ between rollouts and
  demonstrations (lower is closer; bold marks best image-free subset).}
  \label{tab:probe-sigmmd}
  \small
  \begin{tabular*}{\columnwidth}{@{\extracolsep{\fill}}lrrrr@{}}
    \toprule
    & \multicolumn{2}{c}{End-effector path} & \multicolumn{2}{c}{Action sequence} \\
    \cmidrule(lr){2-3}\cmidrule(l){4-5}
    Inputs & Stove & Bowl & Stove & Bowl \\
    \midrule
    $o,\ell,s$ & 1.8 & 4.2 & 13.7 & 10.6 \\
    $o,\ell$ & 3.8 & 3.4 & 12.7 & 11.5 \\
    $o,s$ & 3.2 & 2.4 & 13.6 & 11.4 \\
    $o$ & 6.7 & 4.8 & 12.5 & 12.0 \\
    \midrule
    $\ell,s$ & \textbf{2.6} & \textbf{4.1} & \textbf{13.6} & \textbf{8.0} \\
    $\ell$ & 36.1 & 45.9 & 37.0 & 36.0 \\
    $s$ & 30.3 & 25.5 & 28.9 & 22.8 \\
    None & 52.0 & 41.6 & 41.2 & 47.6 \\
    \bottomrule
  \end{tabular*}
\end{table}

Policies conditioned on camera images $o$ achieve low $\widehat D_{\mathrm{sig}}$
across all subsets ($1.8$ to $6.7$ on paths; Table~\ref{tab:probe-sigmmd}),
because images show both which scene the robot is in and the positions of the
arm and objects. Without $o$, unconditioned rollouts (\emph{None}, $52.0$ and
$41.6$) and language-only rollouts ($\ell$, $36.1$ and $45.9$) drift away from
the demonstrated paths without feedback on the arm's current pose, whereas
state-only rollouts ($s$, $30.3$ and $25.5$) follow demonstrated paths smoothly
yet split between the two tasks from the shared start pose
(Fig.~\ref{fig:condition-probe}). Pairing language and state $(\ell, s)$
resolves both issues: $s$ provides closed-loop pose feedback while $\ell$
specifies the target task, reducing image-free path $\widehat D_{\mathrm{sig}}$
to $2.6$ and $4.1$ ($13.6$ and $8.0$ on actions), close to $(o, \ell, s)$ at
$1.8$ and $4.2$. Consistent SigMMD trends hold in same-scene probes, on GR00T
N1.7~\citep{nvidia2026groot17}, and on
RoboCasa365~\citep{nasiriany2026robocasa365}.

\textbf{Implications for sharing motor experience.}
These findings do not diminish the role of vision: camera images $o$ remain
essential for scene perception and object-level interaction, which $(\ell, s)$
cannot observe. Rather, $(\ell, s)$ captures enough task-level trajectory
structure to convey absent tasks across clients via lightweight non-visual
motor records without sharing images. However, as image-free motor records lack visual grounding, unregulated
co-training risks weakening sensitivity to $o$, motivating Sec.~\ref{sec:method}.

\section{Method}
\label{sec:method}

In each federated round, our method retains FedAvg while augmenting client-side
training with shared image-free motor experience
(Fig.~\ref{fig:federated-cotraining}). Specifically,
clients release and receive lightweight peer motor records
(Sec.~\ref{sec:share}), co-train only the action module on peer motor records
alongside full visually grounded local training (Sec.~\ref{sec:cotrain}), and
weight each sender's records by trajectory consistency
(Sec.~\ref{sec:sender-weight}). At deployment, the aggregated policy $\theta$
runs standard inference under full local observations $(o, \ell, s)$.

\subsection{Shared Motor Experience}
\label{sec:share}

From each local demonstration, client $k$ keeps camera images $o$ local,
encodes $\ell$ via the shared frozen text encoder into an instruction embedding
$e_\ell$ rather than transmitting raw text, and pairs $(e_\ell, s)$ with the
conditioned action chunk $a$ to form a compact image-free \emph{motor record}
$(e_\ell, s, a)$. Following Sec.~\ref{sec:insights}, conditioning action chunks
on both $e_\ell$ and proprioceptive state $s$ retains task disambiguation and
kinematic structure without sharing visual observations. Before federated
training begins, each client uploads these motor records once to the server,
which collects all releases and distributes to client $k$ the peer set
$\mathcal{S}_{-k} = \{(e_\ell, s, a, p) : p \neq k\}$ tagged with sender index
$p$. Because each episode's record occupies only tens of kilobytes rather than
megabytes of multi-view video, this one-time upload adds negligible overhead
compared with multi-round parameter aggregation. Upon receiving
$\mathcal{S}_{-k}$, client $k$ draws a shared mini-batch from $\mathcal{S}_{-k}$
at each local training step: to prevent clients with larger datasets from
dominating, each sample first selects a peer client $p \neq k$ uniformly at
random and then draws an action-chunk start step uniformly across $p$'s
demonstrations together with its paired $(e_\ell, s)$.

\subsection{Federated Co-Training}
\label{sec:cotrain}

Given local demonstrations $\Dataset_k$ and peer motor records $\mathcal{S}_{-k}$,
client $k$ initializes $\theta_k \gets \theta$ in each round and samples
independent mini-batches from $\Dataset_k$ and $\mathcal{S}_{-k}$ at each step
(Fig.~\ref{fig:federated-cotraining}) to minimize
\begin{equation}
  \begin{aligned}
  &\mathbb{E}_{(o,\ell,s,a)\sim\Dataset_k}
    \big[\Loss(\theta_k; a \mid o, \ell, s)\big] \\
  &\quad + \mathbb{E}_{(e_\ell,s,a,p)\sim\mathcal{S}_{-k}}
    \big[\lambda_p\,\Loss(\theta_k; a \mid \varnothing, e_\ell, s)\big],
  \end{aligned}
  \label{eq:cotrain}
\end{equation}
where $\Loss$ is the conditional flow-matching loss (Eq.~\ref{eq:cfm}) and
$\lambda_p \in [0, 1]$ is the sender weight of $p$
(Sec.~\ref{sec:sender-weight}), which scales each shared sample's loss without
altering the uniform sampling in Sec.~\ref{sec:share}. On the shared branch,
$\varnothing$ denotes omitted camera images (masked image tokens in $\pi_{0.5}$
and zeroed frames in GR00T), while $e_\ell$ replaces $\ell$ as task context.

\textbf{Updating only the action module on peer motor records.}
Because vision $o$ remains crucial for scene-level object interaction
(Sec.~\ref{sec:insights}), updating the multimodal
backbone on image-free inputs risks shifting visual--language representations to
disregard camera signals. At each step, we therefore separate parameter updates
across the two branches (Fig.~\ref{fig:federated-cotraining}b): the local loss
on $\Dataset_k$ updates both the backbone and the action module under full
$(o, \ell, s)$ conditioning, whereas the shared loss sends no gradient to the
backbone and updates only the action module (Sec.~\ref{sec:preliminaries}).
Summing and clipping gradients from both branches lets peer motor records
regularize $v_{\theta_k}$ on absent tasks prior to server averaging
$\theta \gets \frac{1}{K}\sum_{k=1}^K \theta_k$, while local data keeps
backbone representations visually grounded.

\subsection{Sender Weighting via Trajectory Consistency}
\label{sec:sender-weight}

Excluding the backbone from shared-branch updates protects visual--language
representations, yet the action module itself still relies on visual features to
refine trajectories. Excessive supervision from image-free records
$(\varnothing, e_\ell, s, a)$ can therefore weaken the aggregated policy's
visual grounding on $o$, motivating a sender-specific weight
$\lambda_p \in [0, 1]$ in Eq.~\ref{eq:cotrain}.

As observed in Sec.~\ref{sec:insights} (Fig.~\ref{fig:condition-probe},
Table~\ref{tab:probe-sigmmd}), tasks with diverse demonstrations depend heavily
on vision to resolve scene variations, whereas consistent trajectories are well
specified by $(\ell, s)$ alone. Sharing diverse trajectories without $o$ trains
peer action modules on ambiguous vision-free targets; we therefore reuse the
path-signature map $\Phi(X)$ from Eq.~\ref{eq:probe-sigmmd} to quantify sender
$p$'s trajectory consistency directly from its released actions.

Concretely, for demonstration $i \in \{1, \ldots, n_p\}$ of a task on sender
$p$, we construct its standardized path $X_i$ from cumulative delta-pose and
gripper commands (or joint targets in joint-space control), matching
Sec.~\ref{sec:insights}, and unit-normalize its signature feature as
$u_i = \Phi(X_i) / \|\Phi(X_i)\|_2$. We then define $\lambda_p$ from the mean
pairwise cosine similarity of distinct demonstrations:
\begin{equation}
  \lambda_p = \operatorname{clip}\!\biggl(\frac{1}{n_p(n_p - 1)}
  \sum_{i \neq j} u_i^\top u_j,\; 0,\; 1\biggr),
  \label{eq:sender-weight}
\end{equation}
averaged equally across tasks when sender $p$ holds multiple tasks. Intuitively,
Eq.~\ref{eq:sender-weight} measures concentration in the signature space
underlying SigMMD: consistent demonstrations cluster $\{u_i\}$ tightly
($\lambda_p \to 1$) to provide clean image-free supervision, whereas unshared
visual variations spread $\{u_i\}$ apart ($\lambda_p \to 0$), automatically
downweighting vision-dependent senders once before training without tuning.

\section{Experiments}
\label{sec:experiments}

\begin{figure*}[t]
\begin{minipage}[t]{\columnwidth}
\centering
\includegraphics[width=\linewidth]{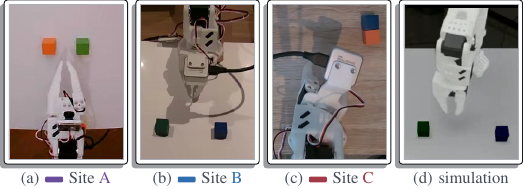}
\caption{\textbf{SO-101 environments.} (a--c)~Real demonstration
collection sites. (d)~Simulated evaluation environment.
\new{Real-robot evaluation runs at Site~C.}}
\label{fig:so101-setup}
\end{minipage}\hfill
\begin{minipage}[t]{\columnwidth}
\centering
\includegraphics[width=\linewidth]{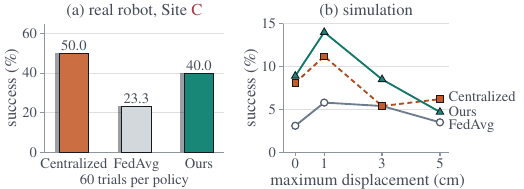}
\caption{\textbf{SO-101 \new{real-robot and} real-to-sim results.}
\new{(a)~Real robot, all six tasks. (b)~Simulated} success over
258 paired layouts per displacement.}
\label{fig:so101-sweep}
\end{minipage}
\end{figure*}

We test our hypothesis across heterogeneous robot clients by evaluating whether
co-training on shared image-free motor experience mitigates cross-client
interference without sharing camera images while preserving visual grounding.

\subsection{Experimental Setup}
\label{sec:experiment-setup}

\textbf{Policies and baselines.}
We evaluate $\pi_{0.5}$~\citep{physicalintelligence2025pi05} and GR00T
N1.7~\citep{nvidia2026groot17}, following each policy's fine-tuning recipe. We
use FedAvg as our main federated baseline, as prior work~\citep{duan2026federated}
and our ablations (Sec.~\ref{sec:ablations}) find it outperforms alternative FL
optimizers on $\pi_{0.5}$. We also compare with centralized training on all
clients' complete demonstrations, starting from the same pretrained checkpoint.

\textbf{Benchmarks.}
On LIBERO~\citep{liu2023libero}, we assign one task to each of eight clients. To
test aggregation under severe client heterogeneity, we select eight of the 40
tasks with the largest minimum pairwise SigMMD between demonstration action
trajectories~\citep{chevyrev2022signature}. On
RoboCasa365~\citep{nasiriany2026robocasa365}, each of eight clients performs a
different task in a different kitchen scene, with 55 demonstrations per client.
Object positions and distractors are randomized. Our real-world setup consists
of three SO-101 clients, each collecting 50 demonstrations for both stacking
orders of a distinct cube-color pair, totaling six tasks and 300 demonstrations.
Across these benchmarks, clients differ in both visual observations and
state--action distributions.

\begin{table}[t]
\centering
\caption{Mean success (\%) on eight SigMMD-selected LIBERO tasks and eight
RoboCasa365 task--kitchen pairs after 100 rounds (mean $\pm$ std over three
seeds).}
\label{tab:benchmark-results}
\small
\setlength{\tabcolsep}{2pt}
\begin{tabular*}{\columnwidth}{@{\extracolsep{\fill}}lrrrr@{}}
\toprule
& \multicolumn{2}{c}{LIBERO} & \multicolumn{2}{c}{RoboCasa365} \\
\cmidrule(lr){2-3}\cmidrule(l){4-5}
Method & $\pi_{0.5}$ & GR00T & $\pi_{0.5}$ & GR00T \\
\midrule
Centralized & \textbf{93.00}{\scriptsize\,$\pm$\,0.87} & 92.58{\scriptsize\,$\pm$\,2.38} & \textbf{61.42}{\scriptsize\,$\pm$\,0.95} & 63.33{\scriptsize\,$\pm$\,1.38} \\
FedAvg & 66.33{\scriptsize\,$\pm$\,3.91} & 63.67{\scriptsize\,$\pm$\,5.14} & 56.58{\scriptsize\,$\pm$\,1.94} & 54.50{\scriptsize\,$\pm$\,2.78} \\
Ours & 90.92{\scriptsize\,$\pm$\,1.18} & \textbf{94.75}{\scriptsize\,$\pm$\,1.09} & 59.33{\scriptsize\,$\pm$\,2.13} & \textbf{63.75}{\scriptsize\,$\pm$\,0.87} \\
\bottomrule
\end{tabular*}
\end{table}

\textbf{Training details.}
All clients participate in every round of 250 local steps: 100 rounds on LIBERO
and RoboCasa365, and 60 rounds on SO-101 ($\pi_{0.5}$). Local and shared batches
contain 16 and 8 samples for GR00T on LIBERO, and 32 and 16 otherwise, using
$\lambda_p$ (Eq.~\ref{eq:sender-weight}) without per-benchmark tuning. FedAvg
and our method run identical local updates (with co-training adding shared
batches), while Centralized matches aggregate local samples.

\textbf{Evaluation.}
All evaluations run standard visually conditioned inference under $(o, \ell, s)$.
On LIBERO and RoboCasa365, we evaluate round-100 policies over 50 rollouts per
task (400 total; training kitchens with clutter on RoboCasa365) across three
training seeds, whereas SO-101 (Sec.~\ref{sec:real-world}) and ablations
(Sec.~\ref{sec:ablations}) use a single seed.

\subsection{Results on LIBERO}
\label{sec:libero-results}

On the SigMMD-selected tasks, our method improves over FedAvg by
24.6 percentage points for $\pi_{0.5}$ and 31.1 points for GR00T
(Table~\ref{tab:benchmark-results}). By supervising each client on actions from tasks
absent from its local data, shared motor experience reduces
specialization to a single task before aggregation. Federated co-training also
comes within 2.1 points of centralized training for $\pi_{0.5}$ and slightly
surpasses it on GR00T ($94.75\%$ vs.\ $92.58\%$), consistent with prior findings
that averaging weights across diverse training runs can improve
generalization~\citep{izmailov2018swa,wortsman2022soups}.

\subsection{Results on RoboCasa365}
\label{sec:robocasa-results}

We use RoboCasa365 to test federated co-training under greater visual
heterogeneity than LIBERO, with clients operating in distinct kitchen scenes
with randomized object positions and distractors. Our method improves over
FedAvg by 2.75 percentage points for $\pi_{0.5}$ and 9.25 points for GR00T
(Table~\ref{tab:benchmark-results}). These gains show that peer motor records support
learning across visually distinct scenes while local demonstrations supply
scene-specific visual grounding. Both policies perform close to their
centralized references ($59.33\%$ vs.\ $61.42\%$ for $\pi_{0.5}$), with GR00T
again slightly exceeding centralized training ($63.75\%$ vs.\ $63.33\%$).

\subsection{\texorpdfstring{\new{Real-Robot and }}{Real-Robot and }Real-to-Sim Results on SO-101}
\label{sec:real-world}

We first evaluate the real-demonstration policies on a physical SO-101 arm at
Site~C (Fig.~\ref{fig:so101-setup}c) over 10 fixed-reset layouts per task (60
paired trials per policy, up to 120\,s each), counting success once the cube is
stacked and the arm clears. Across all six tasks, our method reaches $40.0\%$
success versus $23.3\%$ for FedAvg and $50.0\%$ for Centralized
(Fig.~\ref{fig:so101-sweep}a), improving both Site~C's two local tasks
($50.0\%$ vs.\ $20.0\%$ FedAvg) and the four cross-site tasks from Sites~A
and~B ($35.0\%$ vs.\ $25.0\%$).

To test robustness under controlled spatial perturbations, we further evaluate
the same policies zero-shot in Isaac Sim via RoboLab~\citep{yang2026robolab}
(Fig.~\ref{fig:so101-setup}d) across 258 demonstration-derived layouts perturbed
by up to 0, 1, 3, and 5\,cm (1,032 paired rollouts per policy;
Fig.~\ref{fig:so101-sweep}b). Although unadapted rendering and contact dynamics
cap final stacking below $10\%$ despite reliable cube contact
($86.3\%$--$88.5\%$), our method doubles overall stacking success over FedAvg
($9.0\%$ vs.\ $4.5\%$, with Centralized at $7.8\%$) and raises post-contact
transport above the target cube from $42.4\%$ to $45.6\%$ (Centralized $43.7\%$).
At 5\,cm displacement, our method retains a 6.6-point transport advantage over
FedAvg ($41.5\%$ vs.\ $34.9\%$; Centralized $38.0\%$), whereas stacking narrows
to $4.7\%$ ($3.5\%$ FedAvg, $6.2\%$ Centralized), confirming that peer motor
records anchor coarse transport while displaced placement still relies on local
visual refinement.

\subsection{Ablation Study}
\label{sec:ablations}

\begin{table}[t]
\centering
\caption{Ablation on update scope and sender weighting (round-100 success, \%,
single seed; unweighted variants use $\lambda_p=1$).}
\label{tab:scope-weight-ablation}
\small
\begin{tabular*}{\columnwidth}{@{\extracolsep{\fill}}lrrrr@{}}
\toprule
& \multicolumn{2}{c}{LIBERO} & \multicolumn{2}{c}{RoboCasa365} \\
\cmidrule(lr){2-3}\cmidrule(l){4-5}
Variant & $\pi_{0.5}$ & GR00T & $\pi_{0.5}$ & GR00T \\
\midrule
FedAvg & 65.75 & 58.75 & 56.00 & 54.00 \\
Whole policy ($\lambda_p=1$) & 87.50 & \textbf{95.50} & 29.25 & 59.75 \\
Action only ($\lambda_p=1$) & 88.00 & 94.75 & 57.75 & 59.50 \\
Action only + $\lambda_p$ (Ours) & \textbf{92.25} & 94.25 & \textbf{59.25} & \textbf{64.25} \\
\bottomrule
\end{tabular*}
\end{table}

\textbf{Update scope and sender weighting.}
Table~\ref{tab:scope-weight-ablation} ablates each component against unweighted
co-training ($\lambda_p=1$). Updating all trainable parameters on peer motor
records improves LIBERO, but collapses $\pi_{0.5}$ on visually diverse
RoboCasa365 from $56.00\%$ to $29.25\%$ (whereas GR00T's recipe already freezes
its VLM). Restricting shared updates to the action module eliminates this
collapse ($57.75\%$) while preserving LIBERO gains. Replacing uniform
$\lambda_p=1$ with trajectory-consistency weights $\lambda_p$ automatically
assigns higher weights on LIBERO (mean $0.69$) than on visually diverse
RoboCasa365 ($0.24$) and SO-101 ($0.14$), further improving LIBERO ($\pi_{0.5}$)
to $92.25\%$ and RoboCasa365 to $59.25\%$ and $64.25\%$ without tuning.

\textbf{FL baselines and sample budget.}
On LIBERO ($\pi_{0.5}$, 100 rounds), FedProx~\citep{li2020fedprox} ($44.50\%$),
FedAdam~\citep{reddi2021fedopt} ($55.75\%$), and sample-matched FedAvg with
local batch size 48 ($65.25\%$, vs.\ $65.75\%$ at 32) all fall far short of our
method ($92.25\%$), showing that neither parameter-level drift control nor extra
local samples can substitute for supervision on absent tasks.

\section{Conclusion}
\label{sec:conclusion}

We showed that sharing lightweight, image-free motor experience enables
effective federated learning across heterogeneous VLA clients without
centralizing sensitive, bulky camera videos. Updating only the action module on
peer motor records and weighting senders by trajectory consistency transfers
task-level skills while preserving visual grounding, substantially narrowing the gap
between FedAvg and centralized training. A remaining limitation is that clients
still share frozen instruction embeddings alongside state--action trajectories,
which assumes a shared text encoder and may retain recoverable task
semantics~\citep{morris2023embeddings}. More broadly, our findings suggest that
exploiting how conditioning modalities structure robot behavior offers a
practical path toward privacy-conscious collective robot learning.

\bibliographystyle{plainnat}
\bibliography{references}

\end{document}